\documentclass[twocolumn,letterpaper]{IEEEAerospaceCLS}

\usepackage{amsmath,amssymb}  
\usepackage{graphicx}
\usepackage{url}
\usepackage{xcolor}
\usepackage{microtype}        
\usepackage{comment}          

\usepackage{tcolorbox}
\usepackage{multirow}   
\tcbuselibrary{breakable,skins}

\newif\ifshowrecipes
\showrecipesfalse   

\ifshowrecipes
  
\else
  \excludecomment{recipe}
\fi

\ifshowrecipes
  
\else
  \excludecomment{bullets}
\fi

  {\hspace*{\fill}~\QED\par}

\providecommand{\bR}{\mathbb{R}}

\newcommand{\ignore}[1]{}  

\newcommand{\egf}{EGFSC\(_1\)}
\newcommand{\androw}{\end{tabular}\par\vskip1.0em\begin{tabular}[t]{c}}  

\usepackage[colorlinks=true, urlcolor=blue, linkcolor=black,
            citecolor=black]{hyperref}
\newenvironment{arxivbio}[2]{%
  \normalsize\unitlength 1mm\bigskip\parskip=0pt\par
  \rule{0pt}{39mm}\vspace{-39mm}\par
  \noindent\setbox0\hbox{#2}%
  \ht0=37mm\count10=\ht0\divide\count10 by\baselineskip
  \global\hangindent29mm\global\hangafter-\count10
  \hskip-28.5mm\setbox0\hbox to 28.5mm{\raise-30.5mm\box0\hss}%
  \dp0=0mm\ht0=0mm\box0\noindent\textit{\textbf{#1}}%
}{\par\rmfamily\normalsize}

\begin{document}

\title{Graph-Aware Subspace Clustering for Near-Infrared Spectrometer Analysis}

\author{%
David Biun\textsuperscript{1}, Bryn King\textsuperscript{1}, Kieran Brown\textsuperscript{1},\\
George McDonald\textsuperscript{1}, Ryan Park\textsuperscript{2}, John Lipor\textsuperscript{1}
\androw
\textsuperscript{1}Portland State University\\
Dept. of Electrical and Computer Engineering\\
1900 SW 4th Ave.\\
Portland, OR 97201\\
\{dbiun, brynk, kie, georgem, lipor\}@pdx.edu
\and
\textsuperscript{2}Jet Propulsion Laboratory\\
4800 Oak Grove Dr.\\
Pasadena, CA 91109\\
Ryan.S.Park@jpl.nasa.gov
\thanks{\footnotesize 979-8-3195-1048-8/27/\(\$31.00\) \copyright2027 IEEE}
}

\maketitle

\thispagestyle{plain}
\pagestyle{plain}

\begin{abstract}

Near-infrared imaging spectrometers are critical instruments for planetary and Earth-observing missions, generating high-dimensional datasets characterized by complex, nonlinear spectral structures. Extracting physical meaning, like mineralogy, from these datasets remains an operational challenge for aerospace data systems. In scans of Ceres by the Visible and InfraRed mapping spectrometer (VIR) on NASA's Dawn mission, each pixel represents a spectrum of 432 channels that covers the carbonate, phyllosilicate, and ammonium absorptions. Unsupervised clustering is a promising approach to determining which pixels belong to the same surface unit, but existing methods fall short by treating pixels independently or exhibiting high sensitivity to tuning parameters. We present Graph \(K\)-Subspaces (GKSS), a method that clusters spectra by fitting a union of subspaces (UoS) while incorporating a spatial graph regularization term that encourages co-located pixels to share cluster assignments. Because each cluster is a subspace rather than a single mean spectrum, it can absorb within-unit changes in brightness and grain size, and we choose the graph weight without labels by trading subspace fit against spatial cohesion. On benchmark datasets, GKSS obtains competitive performance with state-of-the-art methods while remaining robust to the choice of its graph parameters. To measure accuracy under mission conditions, we inject coverage gaps, brightness seams, and noise measured from VIR scans into labeled benchmark scenes, so that every degraded result can still be scored. Under these perturbations, GKSS loses at most 5.2 points of balanced accuracy, while the best competing method loses up to 13.8 points. On VIR data from Ceres, GKSS gives stable clusters that do not follow observation seams and, when tuned on the mapped units of Occator crater, gives Cerealia Facula a cluster of its own, separate from the crater floor.
\end{abstract}

\tableofcontents

\section{Introduction}
\label{sec:intro}

Imaging spectrometers on planetary and Earth-observing missions generate hyperspectral data faster than they can be analyzed by hand. The Visible and InfraRed mapping spectrometer (VIR) on NASA's Dawn mission recorded millions of infrared spectra of the dwarf planet Ceres \cite{desanctis2011vir}. These spectra show carbonates and ammoniated phyllosilicates across the surface \cite{desanctis2015ammoniated}, and the bright faculae in Occator crater are dominated by sodium carbonate left by recent
brine activity \cite{scully2020}. Finding other sites that look like Occator is important for understanding how widespread this activity was, and for choosing targets for future missions. Unsupervised clustering is a natural tool for first-pass analysis; it groups pixels with similar spectra into candidate surface units without needing labels. Using clustering this way assumes that accuracy measured on clean, labeled benchmarks carries over to real, unlabeled data with degradations and
coverage gaps.

Clustering methods applied to planetary and laboratory spectra, such as ISODATA, hierarchical clustering, and sparse principal component analysis (PCA) followed by \(K\)-means \cite{zambon2014,damore2017,yousefi2018}, treat each pixel independently and ignore the spatial structure of a planetary surface, where neighboring pixels are likely to share a material \cite{fauvel2013}. Newer methods for large hyperspectral images capture this structure with a spatial graph. Elastic Graph Fusion Subspace Clustering (EGFSC) \cite{zhang2025egfsc} is a recent example that reports leading or competitive accuracy on standard labeled datasets against nine modern clustering methods. EGFSC captures spatial information by grouping pixels into superpixels first before performing clustering. These results, however, depend on two things that VIR data do not provide. First, superpixels need a complete image, while VIR coverage has large gaps and visible seams where the spacecraft's orbital tracks passed and overlapped. Second, the reported scores use parameters tuned against ground-truth labels that must be tailored to each dataset \cite{zhang2025egfsc}. Spacecraft data such as the VIR observations of Ceres have no labels to tune against, so a method that needs precise tuning may be unreliable in practice.

In this paper, we develop a clustering method for VIR spectra that works without labels, with incomplete coverage, and with realistic noise. Our approach builds on the observation that spectra of one surface material change mostly along a few directions (brightness, grain size, small amounts of mixing), so each material is described well by a low-dimensional subspace and pixels next to each other usually belong to the same material. Our method, Graph \(K\)-Subspaces (GKSS), extends \(K\)-subspaces for sequential data \cite{sheng2023tkss} from a sequence to a spatial graph: it fits one subspace per cluster and adds a graph term so that a pixel joins a cluster only if that cluster's subspace also fits its spatial neighbors. The graph is built only over observed pixels, so gaps simply remove edges instead of needing to be filled in during a superpixel construction step like EGFSC's. We test GKSS against four other methods on two standard labeled benchmark datasets, under both supervised and unsupervised parameter tuning, and then under degradations modeled after the VIR data. Without labels, GKSS gives the highest balanced accuracy of the five methods on both scenes; it also changes little when its graph parameters are moved, and loses at most 5.2 balanced-accuracy points under VIR-like gaps, seams, and noise, against up to 13.8 for EGFSC. On Ceres, GKSS gives stable, seam-free units without labels and, when tuned on Occator crater, separates Cerealia Facula from the crater floor.

Our contributions are as follows.

\begin{itemize}
  \item {We extend \(K\)-subspaces for sequential data to a spatial graph built only over observed pixels, so the resulting method, GKSS, clusters gapped data directly without interpolating missing values, and we give label-free rules for choosing its parameters.}
  \item {We compare five clustering methods on Indian Pines and Salinas with both label-tuned and label-free settings, and measure how quickly each loses accuracy as its parameters move away from their tuned values.}
  \item {We measure the coverage gaps, observation seams, and noise of the Dawn VIR data, create a degradation protocol to inject them into the labeled scenes, and show that GKSS loses less accuracy than EGFSC.}
  \item {We apply GKSS to Dawn VIR observations of a region of Ceres that contains Occator crater, check that its label-free clusters are stable and do not follow seams, and show that, when tuned on the mapped units of Occator crater, it separates Cerealia Facula from the crater floor.}
\end{itemize}

The remainder of this paper is organized as follows.
Section~\ref{sec:background} describes the VIR data and their measured degradations, and reviews subspace clustering.
Section~\ref{sec:problem} states the clustering problems and surveys related work.
Section~\ref{sec:method} presents GKSS, a spatial-graph extension of \(K\)-subspaces, and its label-free parameter selection.
Section~\ref{sec:results} reports the benchmark, tuning, and degradation experiments and the application to Ceres.
Section~\ref{sec:conclusion} concludes the paper with limitations and future work.

\section{Background}
\label{sec:background}

This section describes the Dawn VIR data and the problems they present for clustering, and then reviews the union-of-subspaces model that GKSS builds on.

\subsection{Dawn VIR Data and Their Characteristics}

VIR's infrared channel records 432 spectral channels from about 1 to 5 \textmu m \cite{desanctis2011vir}. We use observations from Dawn's Low Altitude Mapping Orbit (LAMO), in which each observation, or ``cube,'' is made of many footprints, each covering about 100\,m\,\(\times\)\,100\,m of the surface. Because Ceres' surface is warm, VIR spectra beyond about 3.5 \textmu m include the surface's own thermal emission in addition to reflected sunlight. We remove bad pixels and then, following Tosi et al.\ \cite{tosi2014}, model the measured radiance as the sum of reflected sunlight, \(R(\lambda)F(\lambda)\), and thermal emission, \(\epsilon(\lambda)B(\lambda, T)\), where \(R\) is the reflectance and \(B\) is the Planck function. We retrieve the surface temperature \(T\) and emissivity \(\epsilon\) for each spectrum from the long-wavelength end (4.5--5.1 \textmu m), using Kirchhoff's law (\(R=1-\epsilon\)), and then subtract the thermal term to obtain reflectance. We then apply a photometric correction, which uses the light-scattering properties of the surface to normalize any effects of viewing geometry \cite{hapke2012,ciarniello2017}. Finally, we average the footprints from all cubes onto a common latitude--longitude grid, so that a pixel is a 2\,km grid cell whose spectrum is the mean of the footprints that fall in it.

\begin{figure}
\centering
\includegraphics{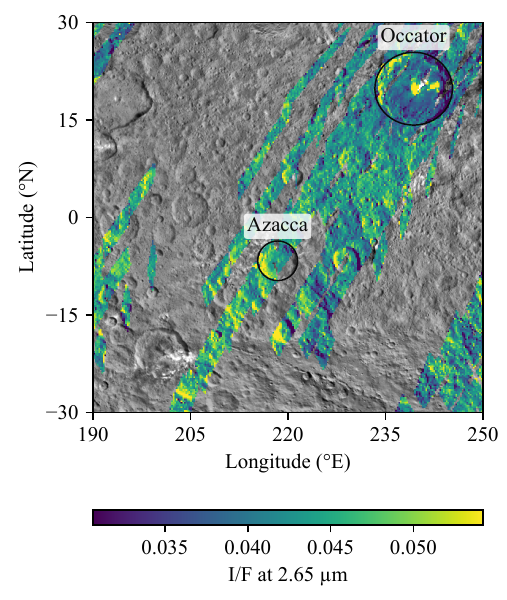}
\caption{\textbf{Dawn VIR LAMO coverage of the study region, averaged onto 2\,km cells and colored by I/F at 2.65\,\textmu m.}}
\label{fig:vir_box}
\end{figure}

Our study region, 30\textdegree S--30\textdegree N, 190--250\textdegree E, includes Occator and Azacca craters; the grid cells covering it hold 1.74 million footprints from 155 cubes. Figure~\ref{fig:vir_box} shows the processed data in this region, with each cell colored by its radiance factor (I/F) at 2.65\,\textmu m and unobserved cells showing the Framing Camera basemap. Because the spacecraft made a limited number of orbits, the data come in narrow, overlapping strips separated by large gaps, and brightness steps are visible where strips from different cubes meet. We measured three properties of the fully processed data that make clustering harder, summarized in Table~\ref{tab:vir}; where possible we used the whole LAMO dataset (869 cubes, 10.8 million footprints), and we measured the noise in the study region.
\begin{itemize}
  \item \textit{Gaps:} the LAMO strips leave about 90\% of the surface unobserved at our grid scale, in large irregular swaths; the coverage masks we inject are taken from the study region, which has higher than average coverage.
  \item \textit{Seams:} across the whole dataset, each cube has its own small brightness offset (about 5.7\%) and spectral-shape residuals, so a boundary between cubes can look like a boundary between materials.
  \item \textit{Noise:} in the study region, the signal-to-noise ratio (SNR) of a single footprint is about 32 when it is measured from differences between neighboring footprints of the same cube, a measure that also counts real surface differences between the two footprints as noise. To measure only the noise that averaging removes, we split the footprints that one cube places in a grid cell into two random halves and compare the two half means. This repeat-noise SNR is 45 for a single footprint and grows only slowly as footprints are averaged, as \(\mathrm{SNR}(n) = 45.2n^{0.20}\), much more slowly than \(\sqrt{n}\), likely because footprints from one cube in one cell overlap. The fit covers \(n=1\)--38, the range with at least 100 pairs per bin, and we hold \(\mathrm{SNR}(n)\) constant above \(n=38\). This is conservative: the few measured points above that range are higher (about 150 at \(n=33\)--48), and by \(n\approx36\) the model already reaches the native SNR of the benchmark scenes (about 91), so no noise is added to those pixels. The benchmark masks have a median of 6--12 footprints per pixel, inside the fitted range; the larger counts of the 2\,km Ceres cells (median 74) are never used to inject noise.
\end{itemize}
In Section~\ref{sec:results:ablation} we inject these measured properties into labeled scenes so that their effect on accuracy can be scored.

\subsection{Union of Subspaces and \texorpdfstring{\(K\)}{K}-Subspaces}

\begin{table}
  \renewcommand{\arraystretch}{1.3}
  \caption{\textbf{VIR LAMO Properties Injected Into the Benchmark Scenes}}
  \label{tab:vir}
  \centering
  \footnotesize

\begin{tabular}{|p{0.30\columnwidth}|p{0.60\columnwidth}|}
\hline
\bfseries Property & \bfseries Measured value (and where) \\
\hline\hline
Coverage gaps (G) & Whole LAMO: 90\% of grid cells unobserved. Injected: study-box coverage masks, 10 on Indian Pines (gap 0.34--0.69), 5 on Salinas (gap 0.54--0.84) \\
\hline
Seams: brightness (S) & Whole LAMO: per-cube offset, \(\sigma_{\log} = 0.057\) (\(\approx\)5.7\%) \\
\hline
Seams: spectral shape (S) & Whole LAMO: per-cube shape residual, RMS 0.020 below 4.2\,\textmu m \\
\hline
Noise (N) & Study box: \(\mathrm{SNR}(n) = 45.2\,n^{0.20}\), \(n\) = footprints per pixel (1--38); fit RMS 0.068 in \(\log\) SNR \\
\hline
Single-footprint SNR & Study box: 32.2 median, 24.9--39.1 (10th--90th pct.) over 152 cubes \\
\hline
Source data & Whole LAMO: 869 cubes, 10.8\,M footprints. Study box (30\textdegree S--30\textdegree N, 190--250\textdegree E): 155 cubes, 1.74\,M footprints \\
\hline
\end{tabular}

\end{table}

The union-of-subspaces (UoS) model describes each cluster by a low-dimensional linear subspace instead of a single center \cite{vidal2011}. Cluster \(k\) is represented by an orthonormal basis \(U_k\in\bR^{D\times d}\), and the distance of a spectrum \(x\) from the cluster is its reconstruction residual \(\|x-U_kU_k^\top x\|_2\). This is well adapted to reflectance spectra, because changes in illumination, grain size, or small amounts of mixing move a spectrum along a few directions, which a subspace captures and a single average spectrum does not. The basis vectors of each cluster can also be plotted as spectra, which in principle shows which absorptions vary within it. \(K\)-subspaces (KSS) fits the model by alternating two steps, setting each \(U_k\) to the top \(d\) eigenvectors of the spectra currently in cluster \(k\) and then reassigning every spectrum to the subspace with the smallest residual \cite{bradley2000kplane,agarwal2004}. The UoS model is used in Section~\ref{sec:problem} as the data model for the clustering problem, and KSS is the algorithm that GKSS extends.

\section{Problem Formulation \& Related Work}
\label{sec:problem}
We treat the VIR data as an \(H \times W\) pixel image of which only a subset \(\mathcal{O}\) is observed, where each pixel is a grid cell (Section~\ref{sec:background}). For each observed pixel \(i \in \mathcal{O}\) we have a preprocessed spectrum \(x_i \in \bR^D\), where \(D\) is the number of spectral channels used, and a grid position \(p_i \in \bR^2\) at the center of its cell. The goal is to assign each observed pixel a label \(z_i \in \{1,\dots,K\}\), where the number of clusters \(K\) is given. For the benchmark scenes \(K\) equals the number of labeled classes; for the label-free Ceres fit \(K\) is fixed before fitting from published maps, and for the Occator-tuned fit it is chosen with the other parameters (Section~\ref{sec:results:realdata}).

For the VIR dataset we model each observed spectrum as a point near one of \(K\) subspaces, distorted by the observation it came from:
\begin{equation}
  x_i = s_i \odot \left(U_{z_i} a_i\right) + e_i, \qquad i\in\mathcal{O},
  \label{eq:model}
\end{equation}
where \(U_k\in\bR^{D\times d}\) is an orthonormal basis for cluster \(k\), whose \(d\) columns are the main directions in which that unit's spectra vary, and \(a_i\in\bR^d\) gives the weights that place pixel \(i\)'s spectrum within the subspace, for example how bright it is or how coarse its grains are, \(s_i\in\bR^D\) is a multiplicative seam factor set by the cube or cubes that observed the pixel, \(\odot\) is elementwise multiplication, and \(e_i\) is noise whose level depends on how many footprints were averaged into the pixel. Equation~(\ref{eq:model}) describes real VIR observations. In Section~\ref{sec:results:ablation} we build VIR-like test scenes by applying the measured seam factors and noise to clean labeled images, so that accuracy can still be scored. We also expect labels to be spatially smooth, since neighboring pixels usually lie on the same surface unit. The model shows the two main difficulties of even well-processed VIR data: \(s_i\) changes in steps at cube boundaries, which can create false cluster boundaries, and \(\mathcal{O}\) has large holes, so methods that need a complete image cannot be applied directly.

Given the observed spectra \(\{x_i\}\), their positions \(\{p_i\}\), and the number of clusters \(K\), the goal is to recover labels \(\{z_i\}\) that match the true surface units, without using any labels to fit the model or to choose its parameters. On the benchmark scenes we measure success primarily with balanced accuracy (BA, Section~\ref{sec:results:setup}), which weights small classes as much as large ones; this matters because rare units such as faculae are often the most interesting. On Ceres, labels exist only for the mapped geologic units of Occator crater; we score those four units with BA and, for the whole region, check that the clusters are stable across random starts and do not line up with observation seams.

The approach relies on two assumptions. \emph{Assumption 1 (A1): Each unit is low-dimensional.} In (\ref{eq:model}), \(d\) is much smaller than \(D\) and the noise \(e_i\) is small compared with the signal \(U_{z_i}a_i\). Physically, this requires that spectra within a unit differ mainly in brightness, grain size, or mild mixing, which is the standard union-of-subspaces assumption \cite{vidal2011}. It can fail where materials mix strongly and nonlinearly; such a unit then needs a larger \(d\) or to be split into several clusters. In our experiments, \(d\) is GKSS's most sensitive parameter (Section~\ref{sec:results:tuning}). \emph{Assumption 2 (A2): Labels are spatially smooth at the scale of the graph.} For most edges of the graph (\(A_{ij}=1\)), the two pixels belong to the same unit, as assumed by spatial-spectral clustering methods \cite{zhang2016sssc}. On the benchmark scenes this holds for 99.9\% of radius-1.5 edges between labeled pixels on Indian Pines and 100\% on Salinas (85\% and 99.8\% at the tuned radii of 8 and 4 pixels). It can fail for units close to the size of the graph neighborhood, such as the faculae at a 2\,km grid spacing, which the label-free Ceres fit absorbs into the crater floor; the Occator-tuned fit, with a smaller graph and \(d\), separates Cerealia but not Vinalia (Section~\ref{sec:results:occator}).

\subsection{Related Work}
\label{sec:related}

Two families of subspace clustering methods are relevant here \cite{vidal2011}.
Self-expressive methods, such as sparse subspace clustering, write each
pixel as a combination of other pixels and cluster the resulting affinity
matrix \cite{elhamifar2013ssc}. They are accurate, but their cost grows
quickly with the number of pixels. Iterative methods such as \(K\)-subspaces
alternate between fitting subspaces and reassigning pixels
\cite{bradley2000kplane,agarwal2004}; their cost grows only linearly with
the number of pixels, robust subspace estimation improves their accuracy
\cite{gitlin2018cop}, and running them as an ensemble gives recovery
guarantees \cite{lipor2021eks}. Both families have been extended to use
neighbor information. Spatial-spectral variants of self-expressive
methods add a spatial prior, since neighboring pixels usually share a
material \cite{zhang2016sssc}, and temporal \(K\)-subspaces (TKSS) adds the
residuals of each point's sequential neighbors to both the assignment and
the subspace update \cite{sheng2023tkss}. To keep self-expressive methods practical on large
scenes, recent work clusters superpixels instead of pixels. EGFSC \cite{zhang2025egfsc}
segments the first principal component image into \(M\) entropy-rate
superpixels \cite{liu2011ers}, fuses a superpixel graph with a band
graph, solves a closed-form self-expressive problem, and partitions the
result with normalized cuts \cite{shi2000ncut}. This design needs a
complete image and a superpixel count tuned to each scene. GKSS instead extends TKSS from a sequence to a spatial
graph over the observed pixels, so the spatial prior enters directly
through each pixel's assignment cost.

A separate line of work maps Ceres and Vesta directly from Dawn VIR data.
Band-parameter studies have mapped carbonates \cite{carrozzo2018} and phyllosilicates \cite{ammannito2016}
across Ceres, and the mineralogy of Occator in detail \cite{raponi2019}.
Unsupervised methods have also been used to find spectrally homogeneous
units. Before Dawn arrived, Zambon et al.\ used ISODATA clustering and
spectral-angle mapping to divide Hubble images of Ceres into four regions
\cite{zambon2014}, and with VIR data they later reported homogeneous
surface units across Ceres \cite{zambon2018}. On Vesta,
D'Amore et al.\ applied hierarchical clustering to about 800,000 VIR
spectra from 75 cubes, finding 19 main clusters and olivine-rich material
at Bellicia crater \cite{damore2017}. Sparse PCA followed by \(K\)-means, used
for mineral identification in laboratory hyperspectral images
\cite{yousefi2018}, is another natural candidate for planetary
data. These methods cluster each spectrum on its own: none uses neighboring
pixels, and none can tell a seam between observations from a real
boundary between materials. GKSS adds both, through a spatial graph
that works directly on gapped, stitched data.

Planetary clustering pipelines for VIR data \cite{zambon2018} choose the number of units by inspection and are not tested on degraded data with known answers, while robustness studies of hyperspectral methods use generic synthetic noise and mostly target supervised classification \cite{ghafari2021}. We have not found another clustering study that degrades labeled scenes with gaps, seams, and noise measured from a planetary spectrometer.

\section{Graph \texorpdfstring{\(K\)}{K}-Subspaces (GKSS)}
\label{sec:method}
\subsection{Overview}
\label{sec:method:overview}
GKSS extends KSS so that the cost of putting a pixel in a cluster also includes how well that cluster fits the pixel's neighbors. Its inputs are the observed spectra, their positions, and the number of clusters \(K\); its outputs are a label for every observed pixel and an orthonormal basis for every cluster. GKSS first preprocesses the spectra, builds a spatial graph over the observed pixels, and initializes labels by running \(K\)-means on pixel positions. It then alternates between fitting a subspace to each cluster and reassigning pixels until the labels stop changing. The user sets three parameters: the subspace dimension \(d\), the graph weight \(\omega\), and the graph radius \(h\). When no labels are available, we choose \(d\) from the largest gap in the eigenvalues of the data (the eigengap) and \(\omega\) from a trade-off between subspace fit and spatial cohesion, and we fix \(h\) (Section~\ref{sec:method:select}).

\subsection{Graph-Regularized Subspace Assignment}
\label{sec:method:comp1}
KSS assigns each pixel using only its own reconstruction error, so a noisy pixel or a small brightness step at a seam can flip its label. GKSS replaces that error with one that also looks at the neighbors. With the residual \(r_{ik}=\|x_i-U_kU_k^\top x_i\|_2\) of pixel \(i\) under cluster \(k\), GKSS approximately solves
\begin{equation}
\min_{\{U_k\},\{z_i\}} \sum_{i\in\mathcal{O}} \Big[\, r_{i z_i} + \frac{\omega}{m} \sum_{j\in\mathcal{O}} A_{ij}\, r_{j z_i} \Big],
\label{eq:gkss}
\end{equation}
where \(A\) is the spatial graph described below and \(m\) is the number of neighbors of an interior pixel. A pixel joins cluster \(k\) only if the subspace \(U_k\) also reconstructs its neighbors well. The weight \(\omega\) is the total weight of the neighbors relative to the pixel itself, so \(\omega=2\) means the neighborhood counts twice as much as the pixel. Setting \(\omega=0\) recovers ordinary KSS \cite{bradley2000kplane,agarwal2004}, so the KSS rows in our experiments show what the graph term adds. Objective (\ref{eq:gkss}) is the TKSS objective \cite{sheng2023tkss} with the sequential window replaced by the spatial graph \(A\), with one change: we use the unsquared residual, which grows more slowly than the squared residual for pixels far from every subspace.

\subsection{Graph on Observed Pixels and Fitting}
\label{sec:method:comp2}
The graph \(A\) is unweighted and built only over the observed pixels \(\mathcal{O}\), so nothing is ever filled in. On the benchmark scenes it connects each observed pixel to every other observed pixel within radius \(h\) on the grid, so a pixel next to a gap simply has fewer neighbors. On Ceres it connects each observed cell to its \(m\) nearest observed cells, so cells next to a gap keep a full neighborhood that reaches across it. The degradation experiments (Section~\ref{sec:results:ablation}) use the radius graph, so they do not test the \(m\)-nearest-neighbor graph used on Ceres; this is a limitation of our robustness results. Next to a gap, the nearest-neighbor graph keeps a full neighborhood, but its edges reach farther and can join cells from different cubes, so it may respond differently to gaps and seams. Before fitting, each band is scaled to \([0,1]\) and each spectrum to unit length. The fit alternates two steps. The \emph{update} step sets \(U_k\) to the top \(d\) eigenvectors of \(\sum_i q_{ik}x_ix_i^\top\), where \(q_k=c_k+(\omega/m)A^\top c_k\) and \(c_k\) is the indicator vector of cluster \(k\), so pixels whose neighbors are in cluster \(k\) also contribute to its subspace. The \emph{assignment} step gives each pixel the cluster with the smallest bracketed cost in (\ref{eq:gkss}). The update step minimizes the weighted sum of \emph{squared} residuals, so with \(\omega>0\) an iteration is not guaranteed to decrease (\ref{eq:gkss}) as it is for KSS and TKSS; we therefore stop when no label changes or after 200 iterations. Unlike EGFSC, which merges pixels into superpixels, GKSS uses spatial information only through the assignment cost, so it has no parameter like the superpixel count that depends on the size of the scene.

\subsection{Label-Free Parameter Selection}
\label{sec:method:select}
When no labels are available, the GKSS parameters must be chosen using only the spectra and their positions. The number of clusters \(K\) is given (Section~\ref{sec:problem}). We fix the size of the graph rather than select it: on the benchmark scenes we use radius \(h=1.5\) pixels, the smallest graph that links each interior pixel to its eight neighbors, and on Ceres we use a fixed number \(m\) of nearest cells (Section~\ref{sec:results:realdata}). In our experiments, no label-free criterion responded to the graph width, while the graph weight \(\omega\) set its strength. For the subspace dimension, we compute the eigenvalues \(\sigma_1^2\ge\sigma_2^2\ge\cdots\) of the covariance of the preprocessed spectra and set \(d=\arg\max_i\,\sigma_i^2/\sigma_{i+1}^2\).

The graph weight requires a different approach. Every fit-based clustering quality metric we tested, including the union-of-subspaces metrics of \cite{lipor2020cq}, is best at \(\omega=0\): the graph term can only increase the residuals, and these metrics give no credit for spatial coherence in return. We therefore trade fit against cohesion directly. For the clustering \(\{z_i\}\) obtained at weight \(\omega\), let \(P_k\) be the projection onto the top-\(d\) principal subspace of cluster \(k\), and define the fit loss and the spatial cohesion
\begin{align}
    f(\omega) &= \frac{1}{|\mathcal{O}|}\sum_{i\in\mathcal{O}}\min_{k}\big\|(I-P_k)x_i\big\|_2^2 \\
    g(\omega) &= \frac{1}{|E|}\sum_{(i,j)\in E}\mathbf{1}[z_i=z_j],
\label{eq:select}
\end{align}
where \(E\) is the edge set of a fixed 8-nearest-neighbor graph on the pixel positions that does not change with the GKSS settings. We fit GKSS over a grid \(0=\omega_0<\omega_1<\dots<\omega_T\), rescale \(f\) and \(g\) to \([0,1]\) over the grid, and select the knee of the resulting curve, i.e., the point \(\big(f(\omega_t),g(\omega_t)\big)\) farthest from the line through its two endpoints. The knee lies where cohesion stops increasing, so it is the smallest graph weight that captures most of the available spatial coherence. Replacing \(g\) with modularity or Moran's \(I\), or replacing the knee with a weighted sum of standardized \(f\) and \(g\), selected the same \(\omega\) in every case we tested.

\section{Experimental Results}
\label{sec:results}
The experiments answer four questions. (Q1) How accurate is GKSS on clean labeled scenes with label-tuned settings, and with label-free settings? (Q2) How much does its accuracy depend on finding exactly the right parameters? (Q3) How much accuracy does it lose under the gaps, seams, and noise measured from VIR? (Q4) On Ceres, does it produce stable units that match known geology without labels, and can it separate the mapped units of Occator crater when tuned on them?

\subsection{Experimental Setup}
\label{sec:results:setup}

\textbf{Datasets.} We use two standard labeled scenes from the Airborne Visible/Infrared Imaging Spectrometer (AVIRIS), Indian Pines \cite{indianpines} and Salinas \cite{salinas}, both with 16 classes (Table~\ref{tab:datasets}). We cluster the full scenes with \(K=16\) and score all labeled pixels. The Ceres data are described with their results below.

\textbf{Baselines.} We compare GKSS with four methods: \egf{}, the first of the three EGFSC variants in \cite{zhang2025egfsc}, run with an adaptation of the authors' released code; KSS, which is GKSS without the graph; sparse PCA followed by \(K\)-means (SPCA+KM) \cite{zou2006spca}; and plain \(K\)-means.

\textbf{Metrics.} Because clusters carry no class names, each clustering is first matched one-to-one to the ground-truth classes with the Hungarian method \cite{kuhn1955}. \emph{Balanced accuracy} (BA), our primary score, is the recall of each class (the fraction of its labeled pixels assigned to the matched cluster) averaged over the 16 classes, so a small class counts as much as a large one. \emph{Accuracy} (Acc) is the fraction of all labeled pixels assigned correctly, and Cohen's \(\kappa\) \cite{cohen1960} is Acc corrected for the agreement expected by chance (\(\kappa=1\) is perfect, \(\kappa=0\) is no better than chance). Higher is better for all three, and only labeled pixels are scored. Each fit starts from a random initialization (seed), so every number is a mean over 10 seeds unless stated otherwise, with \(\pm\) one standard deviation. Differences in BA are given in points, where one point is 0.01.

\textbf{Benchmark-only preprocessing.} On Indian Pines and Salinas, GKSS and KSS also remove the first principal component of the centered spectra before fitting, since on these scenes it mostly carries overall brightness \cite{chavez1989}; this step is not applied to the Ceres data.

\textbf{Two ways of setting parameters.} For each method we report a \emph{supervised} setting: the point of a small joint grid over its main parameters with the highest mean BA (screened on 3 seeds and confirmed on 10). It is chosen by its mean over seeds, not by its best seed, but it uses the labels and is therefore an upper bound on what the method can do. We also report an \emph{unsupervised} setting chosen by rules that use no labels. For GKSS, we use the rules of Section~\ref{sec:method:select}, which select \(d=1\) and \(\omega=2\) (with \(h=1.5\)) on both scenes; the eigengap picks \(d=1\) because, once the first principal component is removed, the eigenvalues decay without a clear gap. For KSS and SPCA+KM, the same eigengap rule gives \(d=1\) on both scenes, and SPCA+KM keeps the default sparsity of the scikit-learn implementation, \(\alpha=1\), fixed before fitting. \(K\)-means has no parameter other than \(K\) and its input scaling; label-free, it uses the same per-band scaling as GKSS and KSS. For \egf{}, we choose \(M\) by the same fit--cohesion knee, with \(k_\mathrm{nn}=5\) and \(\lambda=0.01\) fixed on both scenes. These are the defaults of the released EGFSC code and the authors' tuned Indian Pines values \cite{zhang2025egfsc}, so the label-free \egf{} setting still benefits from label tuning on Indian Pines. In both settings \(K\) is the number of classes. The unsupervised setting uses no labels from any scene. The label-free Ceres fit (Section~\ref{sec:results:realdata}) is different: it uses no Ceres labels but borrows an earlier label-tuned setting from Indian Pines. All settings are fixed after the clean benchmark; nothing is retuned on the degraded scenes.

\begin{table}
  \renewcommand{\arraystretch}{1.3}
  \caption{\textbf{Datasets Used in This Study}}
  \label{tab:datasets}
  \centering
  \footnotesize
  \setlength{\tabcolsep}{3pt}
  \begin{tabular}{|l|c|c|c|c|}
  \hline
  \bfseries Dataset & \bfseries Size & \bfseries \(D\) & \bfseries Labeled & \bfseries \(K\) \\
  \hline\hline
  Indian Pines (AVIRIS) & \(145\times145\) & 200 & 10,249 & 16 \\
  \hline
  Salinas (AVIRIS) & \(512\times217\) & 204 & 54,129 & 16 \\
  \hline
  Ceres VIR LAMO, 2\,km grid & \(246\times246\) & 161 & 2,097 (Occator) & 10 / 20 \\
  \hline
  \end{tabular}
\end{table}

\subsection{Clean Benchmark Comparison}
\label{sec:results:main}

For Q1, Table~\ref{tab:clean} shows that GKSS is competitive when labels are used for tuning and is the most accurate of the five methods when they are not. With label-tuned settings, GKSS has the highest BA on Indian Pines (0.635, against 0.630 for \egf{}). On Salinas, \egf{} leads (0.738), the two simplest methods, SPCA+KM and \(K\)-means, come next (0.685 and 0.684), and GKSS is 8.2 points behind \egf{}. The two \(K\)-means rows differ on Salinas because \(K\)-means still has one choice, its input scaling: with labels, the grid picks a whole-scene scaling (0.684), while the label-free fit uses the per-band scaling of GKSS and KSS (0.488). On Indian Pines the labels pick the per-band scaling, so the two rows are the same fit. This trend changes when no labels are used. \egf{} loses 21.1 BA points on Indian Pines and 18.2 on Salinas, while GKSS loses 14.6 and 3.2. As a result GKSS has the highest unsupervised BA on both scenes, 0.489 and 0.624, compared with 0.420 and 0.556 for the next best method. The comparison with KSS shows where this comes from: KSS uses the same subspace model without the graph and is 21.9 and 9.9 points lower than GKSS with tuned settings, and 7.3 and 12.3 points lower without labels, so much of GKSS's accuracy comes from the spatial term. On Indian Pines the label-tuned KSS setting is also \(d=1\), so its label-tuned and label-free rows are the same fit. The supervised \egf{} score on Indian Pines has zero spread because the method is deterministic at \(M=25\); that single fit is also the maximum of the grid, which matters for the sensitivity results below.

\begin{table*}
  \renewcommand{\arraystretch}{1.25}
  \caption{\textbf{Clean Benchmark Scores With Label-Tuned (Supervised) and Label-Free (Unsupervised) Settings, \(K=16\)}}
  \label{tab:clean}
  \centering
  \footnotesize
  \setlength{\tabcolsep}{3pt}

\begin{tabular}{|l|l|c|c|c||c|c|c|}
\hline
 & & \multicolumn{3}{c||}{\bfseries Supervised (label-tuned)} & \multicolumn{3}{c|}{\bfseries Unsupervised (label-free)} \\
\bfseries Scene & \bfseries Method & BA \(\uparrow\) & Acc \(\uparrow\) & \(\kappa\) \(\uparrow\) & BA \(\uparrow\) & Acc \(\uparrow\) & \(\kappa\) \(\uparrow\) \\
\hline\hline
\multirow{5}{*}{Indian Pines} & GKSS & \textbf{0.635\(\pm\)0.023} & \underline{0.601\(\pm\)0.026} & \underline{0.556\(\pm\)0.027} & \textbf{0.489\(\pm\)0.013} & 0.382\(\pm\)0.010 & \underline{0.330\(\pm\)0.012} \\
\cline{2-8}
 & EGFSC\(_1\) & \underline{0.630\(\pm\)0.000} & \textbf{0.631\(\pm\)0.000} & \textbf{0.588\(\pm\)0.000} & 0.419\(\pm\)0.036 & \textbf{0.432\(\pm\)0.021} & \textbf{0.375\(\pm\)0.021} \\
\cline{2-8}
 & KSS & 0.416\(\pm\)0.016 & 0.306\(\pm\)0.011 & 0.249\(\pm\)0.012 & 0.416\(\pm\)0.016 & 0.306\(\pm\)0.011 & 0.249\(\pm\)0.012 \\
\cline{2-8}
 & SPCA+KM & 0.454\(\pm\)0.019 & 0.394\(\pm\)0.007 & 0.325\(\pm\)0.008 & 0.364\(\pm\)0.007 & 0.362\(\pm\)0.010 & 0.274\(\pm\)0.010 \\
\cline{2-8}
 & \(K\)-means & 0.420\(\pm\)0.010 & 0.393\(\pm\)0.005 & 0.322\(\pm\)0.006 & \underline{0.420\(\pm\)0.010} & \underline{0.393\(\pm\)0.005} & 0.322\(\pm\)0.006 \\
\hline
\multirow{5}{*}{Salinas} & GKSS & 0.656\(\pm\)0.039 & \underline{0.680\(\pm\)0.038} & \underline{0.645\(\pm\)0.043} & \textbf{0.624\(\pm\)0.016} & \textbf{0.652\(\pm\)0.025} & \textbf{0.611\(\pm\)0.029} \\
\cline{2-8}
 & EGFSC\(_1\) & \textbf{0.738\(\pm\)0.006} & \textbf{0.707\(\pm\)0.007} & \textbf{0.674\(\pm\)0.007} & \underline{0.556\(\pm\)0.010} & \underline{0.627\(\pm\)0.013} & \underline{0.579\(\pm\)0.014} \\
\cline{2-8}
 & KSS & 0.557\(\pm\)0.047 & 0.537\(\pm\)0.042 & 0.492\(\pm\)0.045 & 0.501\(\pm\)0.031 & 0.478\(\pm\)0.032 & 0.428\(\pm\)0.034 \\
\cline{2-8}
 & SPCA+KM & \underline{0.685\(\pm\)0.012} & \underline{0.680\(\pm\)0.003} & 0.644\(\pm\)0.003 & 0.467\(\pm\)0.021 & 0.470\(\pm\)0.019 & 0.424\(\pm\)0.020 \\
\cline{2-8}
 & \(K\)-means & 0.684\(\pm\)0.007 & 0.670\(\pm\)0.002 & 0.633\(\pm\)0.002 & 0.488\(\pm\)0.022 & 0.560\(\pm\)0.019 & 0.511\(\pm\)0.020 \\
\hline
\end{tabular}
\par\smallskip\footnotesize Every cell is mean \(\pm\) standard deviation over 10 seeds. Bold = best, underline = second best within a scene and column. Supervised settings are the joint-grid best (argmax) settings; unsupervised settings are chosen without labels.

\end{table*}

\subsection{Sensitivity to Tuning}
\label{sec:results:tuning}

\begin{figure*}
\centering
\includegraphics{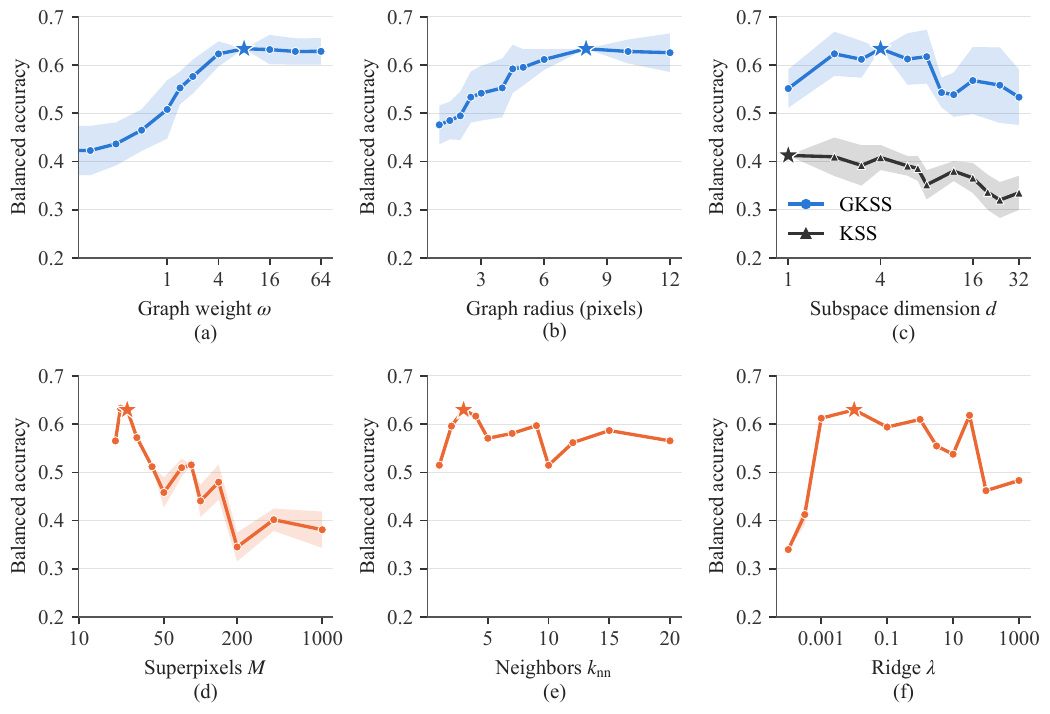}
\caption{\textbf{Balanced accuracy on Indian Pines as one parameter at a time moves away from its tuned value (star): (a) GKSS graph weight \(\omega\), (b) GKSS graph radius, (c) GKSS and KSS subspace dimension \(d\), (d) \egf{} superpixel count \(M\), (e) \egf{} neighbors \(k_\mathrm{nn}\), and (f) \egf{} ridge \(\lambda\).}}
\label{fig:accuracy}
\end{figure*}

For Q2, Figure~\ref{fig:accuracy} shows that GKSS depends much less on precise tuning than \egf{}: its accuracy changes slowly as its graph parameters move, while \egf{}'s accuracy sits on narrow peaks. This also explains why the two methods differ so much in the label-free setting. Each panel moves one parameter and holds the others at the supervised setting; lines are means over five seeds, and bands are 95\% intervals of the paired change from the tuned value. For GKSS on Indian Pines, BA stays within 0.011 of the tuned value for every graph weight from \(\omega=4\) to 64, and changes little for graph radii above the tuned value; it drops only when the graph is made much smaller (8 points at radius 4). The subspace dimension \(d\) is the most sensitive GKSS parameter: BA is flat from \(d=2\) to 8 but 7--10 points lower for \(d\ge10\). For \egf{}, each tuned value is a sharp peak: moving the superpixel count from \(M=25\) to 30 costs about 6 points, and every non-tuned \egf{} setting we tested on Indian Pines scores below the tuned GKSS value, the closest (\(M=22\)) by 0.001.

Table~\ref{tab:sweeps} summarizes this for both scenes as the average change in BA over all settings within a factor of two of the tuned value. For the GKSS graph weight the average change is \(-0.003\) on Indian Pines and \(-0.004\) on Salinas, and BA stays within 0.05 of the tuned value over the whole window; the radius behaves similarly (\(-0.020\) and \(-0.006\)). For \egf{}, the average change for \(M\) is \(-0.071\) on Indian Pines and \(-0.100\) on Salinas, and on Salinas
\(k_\mathrm{nn}\) and \(\lambda\) are just as sharp (\(-0.106\) and \(-0.054\)). The one GKSS weakness is \(d\) on Salinas (\(-0.050\)): the tuned \(d=4\) is a local peak, the other values from \(d=1\) to 8 score 3 to 6 points lower (13 at \(d=6\)), and BA falls 8 to 12 points for \(d\ge10\). Because every supervised setting was picked as the best point on the same labels, part of each peak is selection; this affects all methods, but sharp peaks like \egf{}'s benefit most. For a dataset without labels, such as Ceres, these results mean that a reasonable but untuned GKSS graph setting gives close to its best accuracy.

\begin{table}
\renewcommand{\arraystretch}{1.25}
\caption{\textbf{Average Change in BA Within a Factor of Two of Each Tuned Parameter}}
\label{tab:sweeps}
\centering
\footnotesize
\setlength{\tabcolsep}{3pt}

\begin{tabular}{|l|l|c|c||c|c|}
\hline
 & & \multicolumn{2}{c||}{\bfseries Indian Pines} & \multicolumn{2}{c|}{\bfseries Salinas} \\
\bfseries Method & \bfseries Parameter & \(\overline{\Delta\mathrm{BA}}\) & Good & \(\overline{\Delta\mathrm{BA}}\) & Good \\
\hline\hline
GKSS & \(\omega\) & \underline{\(-\)0.003\(\pm\)0.012} & \textbf{100\%} & \(-\)0.004\(\pm\)0.016 & \textbf{100\%} \\
 & radius & \(-\)0.020\(\pm\)0.023 & \underline{86\%} & \(-\)0.006\(\pm\)0.019 & \textbf{100\%} \\
 & \(d\) & \(-\)0.014\(\pm\)0.034 & \textbf{100\%} & \(-\)0.050\(\pm\)0.022 & \underline{57\%} \\
\hline
EGFSC\(_1\) & \(M\) & \(-\)0.071\(\pm\)0.004 & 33\% & \(-\)0.100\(\pm\)0.005 & 20\% \\
 & \(k_\mathrm{nn}\) & \(-\)0.018\(\pm\)0.000 & 75\% & \(-\)0.106\(\pm\)0.016 & 25\% \\
 & \(\lambda\) & \(-\)0.013\(\pm\)0.000\(^\ddagger\) & \textbf{100\%} & \(-\)0.054\(\pm\)0.007\(^\ddagger\) & 33\% \\
\hline
KSS & \(d\) & \textbf{\(-\)0.001\(\pm\)0.020\(^\ddagger\)} & \textbf{100\%} & \(-\)0.044\(\pm\)0.036 & 40\% \\
\hline
SPCA+KM & \(d\) & \(-\)0.022\(\pm\)0.022 & \textbf{100\%} & \textbf{+0.002\(\pm\)0.011} & \textbf{100\%} \\
 & \(\alpha\) & \(-\)0.006\(\pm\)0.016\(^\ddagger\) & \textbf{100\%} & \underline{\(-\)0.001\(\pm\)0.012\(^\ddagger\)} & \textbf{100\%} \\
\hline
\end{tabular}
\par\smallskip\footnotesize \(\overline{\Delta\mathrm{BA}}\): mean change in BA over all parameter settings within a factor of two of the tuned value (one octave each side), paired by seed, \(\pm\) 95\% interval over 5 seeds. Good: fraction of the tested settings in that window whose BA stays within 0.05 of the tuned value. Bold = best, underline = second best in that column (higher \(\overline{\Delta\mathrm{BA}}\) and higher Good). \(^\ddagger\)Grid coarser than a factor of two: the nearest tested value on each side is used. \(K\)-means is not listed: apart from \(K\), its only setting is the input scaling, a categorical choice.

\end{table}

\subsection{Robustness to VIR-Like Degradation}
\label{sec:results:ablation}
\begin{figure*}
\centering
\includegraphics{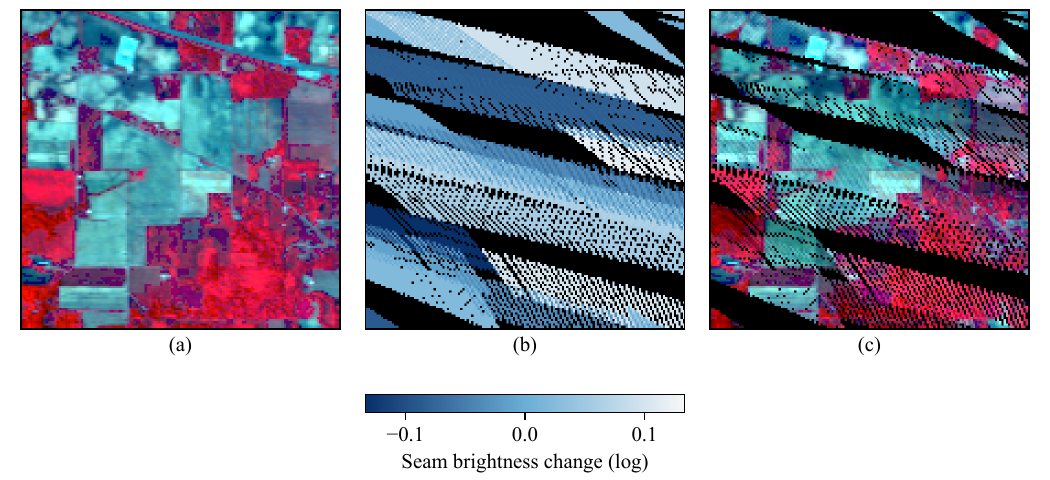}
\caption{\textbf{VIR-like degradation of Indian Pines (mask 1): (a) clean scene, (b) LAMO coverage and seam offsets, and (c) degraded scene with gaps, seams, and noise.}}
\label{fig:vir}
\end{figure*}

\begin{table*}
\renewcommand{\arraystretch}{1.2}
\caption{\textbf{Balanced Accuracy Under VIR-Like Degradation With the Clean-Benchmark Settings}}
\label{tab:degraded}
\centering
\footnotesize
\setlength{\tabcolsep}{3pt}

\begin{tabular}{|l|l|l|c|c|c|c||c|}
\hline
\bfseries Scene & \bfseries Setting & \bfseries Method & Clean & G & G+S & G+S+N & \(\Delta\)BA \\
\hline\hline
\multirow{4}{*}{\shortstack[l]{Indian Pines\\(10 masks)}} & \multirow{2}{*}{Sup.} & GKSS & \underline{0.614\(\pm\)0.024} & \textbf{0.603\(\pm\)0.030} & \textbf{0.564\(\pm\)0.025} & \textbf{0.562\(\pm\)0.022} & \textbf{\(-\)0.052\(\pm\)0.020\(^*\)} \\
\cline{3-8}
 &  & EGFSC\(_1\) & \textbf{0.637\(\pm\)0.029} & \underline{0.560\(\pm\)0.061} & \underline{0.534\(\pm\)0.026} & \underline{0.546\(\pm\)0.024} & \underline{\(-\)0.092\(\pm\)0.022\(^*\)} \\
\cline{2-8}
 & \multirow{2}{*}{Unsup.} & GKSS & \textbf{0.499\(\pm\)0.011} & \underline{0.491\(\pm\)0.020} & \textbf{0.478\(\pm\)0.031} & \textbf{0.472\(\pm\)0.029} & \textbf{\(-\)0.027\(\pm\)0.021\(^*\)} \\
\cline{3-8}
 &  & EGFSC\(_1\) & \underline{0.493\(\pm\)0.020} & \textbf{0.510\(\pm\)0.051} & \underline{0.469\(\pm\)0.032} & \underline{0.460\(\pm\)0.023} & \underline{\(-\)0.033\(\pm\)0.022\(^*\)} \\
\hline
\multirow{4}{*}{\shortstack[l]{Salinas\\(5 masks)}} & \multirow{2}{*}{Sup.} & GKSS & \underline{0.668\(\pm\)0.012} & \textbf{0.642\(\pm\)0.043} & \textbf{0.621\(\pm\)0.016} & \textbf{0.620\(\pm\)0.026} & \textbf{\(-\)0.048\(\pm\)0.032\(^*\)} \\
\cline{3-8}
 &  & EGFSC\(_1\) & \textbf{0.734\(\pm\)0.014} & \underline{0.630\(\pm\)0.045} & \underline{0.609\(\pm\)0.018} & \underline{0.596\(\pm\)0.030} & \underline{\(-\)0.138\(\pm\)0.033\(^*\)} \\
\cline{2-8}
 & \multirow{2}{*}{Unsup.} & GKSS & \textbf{0.610\(\pm\)0.014} & \textbf{0.602\(\pm\)0.055} & \textbf{0.609\(\pm\)0.055} & \textbf{0.602\(\pm\)0.060} & \underline{\(-\)0.008\(\pm\)0.085} \\
\cline{3-8}
 &  & EGFSC\(_1\) & \underline{0.513\(\pm\)0.034} & \underline{0.584\(\pm\)0.049} & \underline{0.577\(\pm\)0.016} & \underline{0.555\(\pm\)0.033} & \textbf{+0.042\(\pm\)0.078} \\
\hline
\end{tabular}
\par\smallskip\footnotesize BA is mean \(\pm\) standard deviation over masks (each mask averaged over seeds 0--9). Clean is the full scene scored on the same observed labeled pixels as each mask. G = coverage gaps, S = seams, N = count-dependent noise. \(\Delta\)BA = G+S+N minus Clean, in the same BA units, paired by mask and seed, \(\pm\) 95\% interval over masks; \(^*\) = 95\% interval over masks excludes zero. Bold = best, underline = second best within a scene and setting.

\end{table*}
To answer Q3, we inject the measured VIR properties onto the labeled scenes so that accuracy can still be scored (Figure~\ref{fig:vir}). Each mask is a window of the real LAMO coverage from our Ceres study region, with one VIR grid cell mapped to one benchmark pixel. We searched all placements and kept those in which all 16 classes keep at least 10 labeled pixels, which gave 10 masks for Indian Pines (34--69\% unobserved) and 5 for Salinas (54--84\% unobserved). We then add the degradations in order: \emph{G}, the coverage gaps; \emph{G+S}, plus seams, where each pixel takes the brightness and shape offsets of the real cubes that covered that cell; and \emph{G+S+N}, plus noise set by the real footprint count of each cell through SNR\((n)\). Figure~\ref{fig:vir} shows one Indian Pines mask, which leaves 34\% of the pixels unobserved, together with the seam offsets it applies. GKSS clusters only the observed pixels. \egf{} needs a complete image, so its gaps are filled with the nearest observed spectrum, and only observed pixels are scored. No parameters are changed from the clean benchmark: every cell uses the supervised or unsupervised setting of Table~\ref{tab:clean}, and each condition is fitted with 10 seeds on every mask.

GKSS loses less accuracy than \egf{} under VIR-like degradation (Table~\ref{tab:degraded}). From clean data to G+S+N, GKSS loses at most 5.2 BA points in any scene and setting, while label-tuned \egf{} loses 9.2 points on Indian Pines and 13.8 on Salinas. Most of the \egf{} loss comes as soon as the gaps are added (7.8 and 10.3 points), whereas the gaps alone cost GKSS 1.1 and 2.7 points. As a result, the clean-data lead of \egf{} disappears. On Indian Pines with tuned settings, GKSS is ahead at every degradation level, by 3.0 to 4.3 points under gaps and seams. On Salinas, \egf{} leads by 6.5 points on clean data but trails GKSS by 1.1 to 2.5 points once the data are degraded, a margin within the variation between masks. Without labels, the two methods lose similar amounts on Indian Pines (2.7 and 3.3 points); on Salinas the label-free \egf{} score even rises under degradation (\(+4.2\) points), but GKSS remains ahead at every level, and none of these label-free differences exceeds the variation between masks.

Two observations help explain these results. First, the measured noise matters much less than gaps and seams: adding noise changes BA by between \(-2.2\) and \(+1.1\) points for every method, and an optimistic \(\sqrt{n}\) noise model gives the same conclusion. Second, the methods differ in how they see the gaps. Gaps alone cost GKSS 0.8 to 2.7 points, none of them significant, because GKSS builds its graph only between observed pixels and never uses invented spectra. \egf{} draws its superpixels on a filled first-principal-component image, where both the filled gaps and the seams appear as edges. Seams are where label-tuned GKSS loses most: 3.9 points on Indian Pines (significant) and 2.1 on Salinas, compared with 1.3 points and no loss for the label-free setting. A likely reason is that the tuned graphs are larger (radius 8 and 4 pixels, against 1.5), so more of their edges cross a seam.


\subsection{Application to Dawn VIR Observations of Ceres}
\label{sec:results:realdata}

\subsubsection{Data and Settings}
To answer Q4, we apply GKSS to the study region of Section~\ref{sec:background}, the same region used to build the degradation masks. The footprints are averaged onto a 2\,km grid of \(246\times246\) cells, giving 18,520 observed cells from the 153 cubes with footprints strictly inside the region, with a median of 74 footprints per cell; 69\% of the grid is unobserved. The cube count depends on the step: 153 cubes have footprint centers strictly inside the region, the 155 of Section~\ref{sec:background} and Table~\ref{tab:vir} also include two that reach only the grid cells along its edge, and the single-footprint SNR uses the 152 of these with enough neighboring footprints. We use 2.61--4.24\,\textmu m with three single-channel spikes removed (\(D=161\)). We set the reference cluster count to \(K_0=10\) by counting the units in published maps \cite{raponi2019}: the Cerealia and Vinalia faculae, the Occator floor and ejecta, Azacca, two background types, dark material, and one or two catch-all units. We fit GKSS at each \(K\) from \(K_0-2\) to \(K_0+2\) with ten seeds per
value. The other parameters use no Ceres labels, but they do not come from the rules of Section~\ref{sec:method:select}. We transferred an earlier label-tuned GKSS setting from Indian Pines, \(d=8\) and \(\omega=4\) on a graph of 80 neighbors, which was the supervised setting before the final grid search of Table~\ref{tab:clean} replaced it. On Ceres the graph joins each cell to its \(m=80\) nearest cells, which spans a radius of about 5 cells (10\,km). This fit is therefore label-free only on Ceres, since its setting carries label information from Indian Pines. Because no ground-truth labels are known for the entire region, we report no accuracy. Instead, we test whether the clusters are stable across seeds, whether they follow observation seams, and whether they correspond to known geology. A second, \emph{Occator-tuned} fit uses the only labels available on Ceres, the geologic map of Occator crater \cite{scully2019}, to select the GKSS parameters (Section~\ref{sec:results:occator}).

\begin{figure*}
\centering
\includegraphics{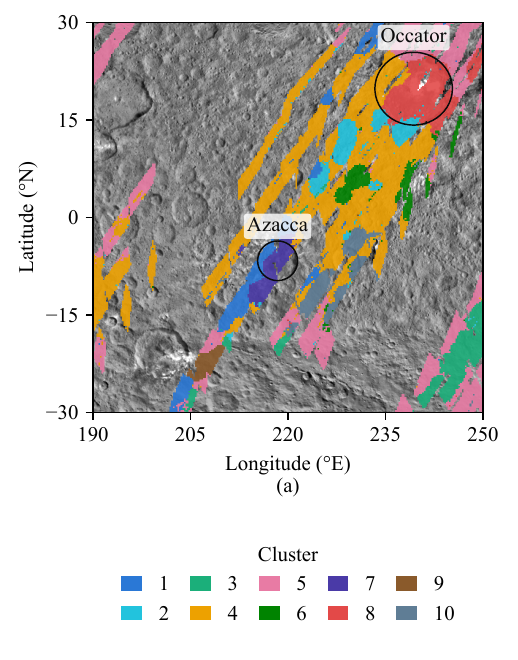}\hfill
\includegraphics{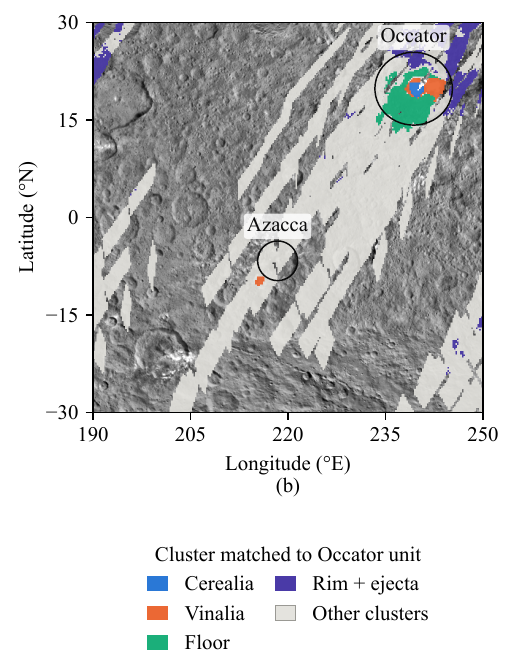}
\caption{\textbf{GKSS cluster maps of the Ceres study region: (a) label-free fit at \(K_0=10\) and (b) Occator-tuned fit at \(K=20\) (seed 0).}}
\label{fig:ceres_map}
\end{figure*}

\subsubsection{Label-Free Fit: Cluster Maps, Stability, and Seams}
In Figure~\ref{fig:ceres_map}(a), GKSS splits the region into compact, spatially coherent units, and their boundaries cut across the LAMO strips rather than tracing them. Occator falls in cluster 8 and Azacca in cluster 7. We ran several checks on this map. The clustering is fairly stable: maps from different random seeds agree with a mean adjusted Rand index of 0.70 \cite{hubert1985ari}, and five of the ten clusters, which together hold 78\% of the cells, show up in at least 8 of the 10 seeds.
We also asked whether the clusters simply follow the seams between source cubes. To evaluate this, we shifted the cluster labels by a whole block of cells, which keeps the map spatially coherent but breaks any tie to particular cubes, and compared how strongly clusters and cubes were associated before and after. The real map is barely more aligned with the cubes than the shifted ones (Cram\'er's V of 0.72 against 0.69, \(p=0.32\)), so spatial coherence alone explains the overlap. This matches the benchmarks, where seams cost label-free GKSS at most 1.3 points (and up to 3.9 with the larger label-tuned graphs). Incidence angle is strongly associated with the clusters (\(\eta^2=0.40\)), but this is not a photometric artifact. Where the same ground was observed more than once, band depths change by at most 0.001 per 10\textdegree{} of incidence, so the association reflects where cells sit along the strips.

\subsubsection{Occator-Tuned Fit: Separating Cerealia Facula}
\label{sec:results:occator}
In the label-free fit, Occator crater falls into a single GKSS cluster that holds both faculae, most of the crater floor, and the ejecta just beyond the rim. The cluster is stable across seeds but not across \(K\), and it does not separate the faculae from the floor. To test whether GKSS can make that distinction when its parameters are chosen for it, we tuned it on the only part of the region with a published geologic map, in the same way the supervised settings were chosen on the benchmarks. We transferred four units of the Occator map of Scully et al.\ \cite{scully2019} onto the 2\,km grid (Cerealia Facula, Vinalia Faculae, the rest of the crater floor, and the rim and near ejecta), drawn as discs and rings at the published sizes rather than traced from the map, and searched the graph and preprocessing settings for the one that best recovers them.

The search shows that GKSS needs both its graph term and the right preprocessing. The graph term has the greatest impact; without it, BA stays low and the units never separate regardless of preprocessing, while a strong graph over a neighborhood several kilometers wide raises BA substantially. The graph alone, however, isolates only Cerealia. Separating Vinalia as well requires keeping the first principal component, a larger \(K\) than the reference value, and, in most cases, extra weight on the carbonate channels (the 3.3--4.2\,\textmu m channels multiplied by 3). The selected setting (\(\omega=8\), \(m=48\), \(d=2\), \(K=20\), first principal component kept, carbonate channels weighted by 3) matches each of the four units to a different cluster in every seed, gives maps that agree closely across seeds, and, like the label-free fit, does not follow the seams between source cubes. It reaches a BA of 0.68 on the four mapped units. Because the same units were used both to choose the setting and to score it, this BA is an upper bound, as for the supervised benchmark settings. The selected setting also does not carry over to a fit on a crop around the crater.

\begin{figure}
\centering
\includegraphics{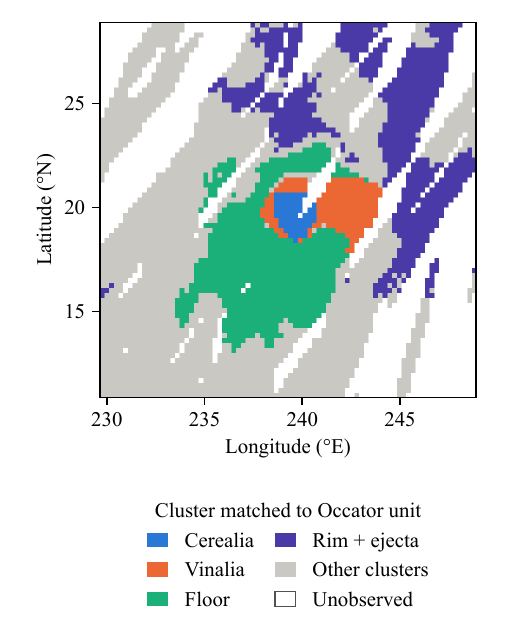}
\caption{\textbf{Occator-tuned GKSS map near Occator crater.}}
\label{fig:occator}
\end{figure}

\begin{figure*}
\centering
\includegraphics{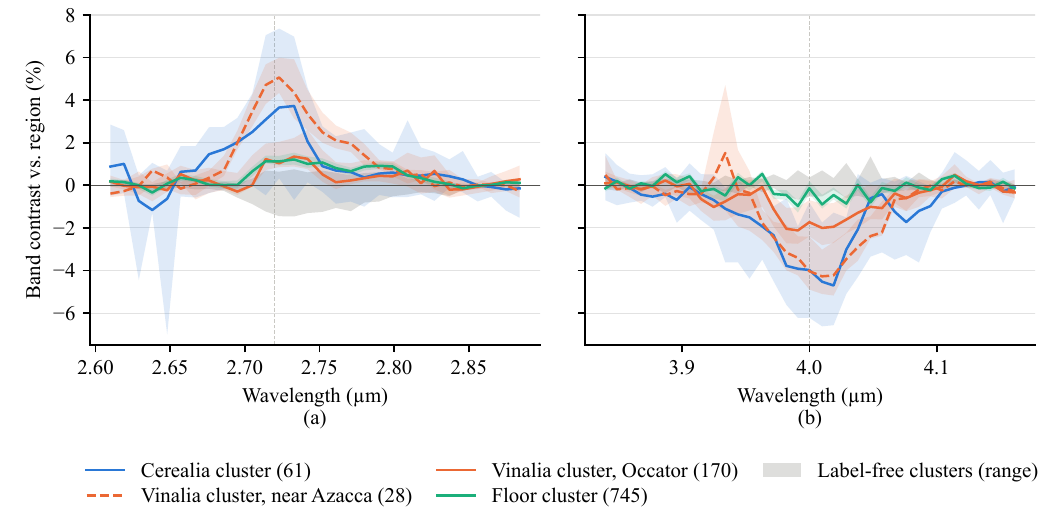}\hfill
\caption{\textbf{Band strength of the Ceres units relative to the region: (a) OH band at 2.7\,\textmu m and (b) carbonate band at 4.0\,\textmu m.}}
\label{fig:ceres_composition}
\end{figure*}

Figure~\ref{fig:occator} shows what the tuned fit recovers. Cerealia now has a compact cluster of its own, the separation of a facula from the floor that the label-free fit did not achieve. Vinalia is grouped with the floor immediately around both faculae, so its cluster is better read as near-facula floor than as Vinalia alone. The floor cluster lies almost entirely inside the crater, while the rim and near ejecta are recovered poorly (recall 0.25), much of them merging with the surrounding plains. Outside Occator, the Vinalia cluster appears only southwest of Azacca crater (Figure~\ref{fig:ceres_map}(b)).

\subsubsection{Composition of the Tuned Units}

To check whether the units differ in composition and not only in brightness, we divide each unit's median spectrum by the median of the whole region and then by a straight line through the shoulders of each band, so that zero means the same band strength as the region, positive values a weaker band, and negative values a deeper one (Figure~\ref{fig:ceres_composition}; shading shows bootstrap 95\% intervals). The five seed-stable label-free clusters (gray in Figure~\ref{fig:ceres_composition}) stay within 1.4\% of the region at 2.72\,\textmu m and within 0.6\% at 4.0\,\textmu m. This is expected, because the phyllosilicate and ammonium bands are nearly uniform across Ceres \cite{ammannito2016}, and differences this small are comparable to the leftover thermal emission and channel artifacts in the data, so we do not interpret the background units mineralogically. The Occator-tuned units are different. The Cerealia cluster has a 4.1\% deeper carbonate band than the region (95\% interval 1.5--6.2\%) and a 3.5\% weaker OH band, although the OH interval reaches zero because the cluster has only 61 cells. This is the combination expected where sodium carbonate dominates and phyllosilicates are weaker \cite{scully2020}. The Vinalia-cluster cells near Azacca show the same combination more clearly (OH 4.7\% weaker, 3.9--5.9\%; carbonate 3.9\% deeper, 2.7--4.7\%), and the cluster's Occator cells and the floor lie between these and the background. The tuning used only the outlines of Occator's units, but the selected setting weights the 3.3--4.2\,\textmu m channels by 3 before clustering, so the clusters were steered toward differences in the carbonate range and the deeper carbonate band is partly built in by that choice. The spectra in Figure~\ref{fig:ceres_composition} are the unweighted data, so the band depths themselves are measured, but only the weaker OH band, at channels that were not weighted, is a signature the clustering found on its own. We read the carbonate band only as a local dip, because across the region its depth from a straight continuum partly tracks the leftover thermal slope (Spearman \(\rho=0.72\)).

\subsubsection{Connection to the Benchmarks}
The Ceres results are consistent with the controlled experiments. The data have more gaps than our masks (69\% unobserved), but GKSS clusters only observed cells. Without labels, the seed agreement falls inside the range measured on degraded benchmarks and, as on the benchmarks, the clusters do not follow seams. With labels for one crater, the result mirrors the supervised benchmark rows: tuning lets GKSS give Cerealia Facula a cluster of its own while its maps still pass the stability and seam checks, and the graph term is needed to do so. Taken together, this suggests GKSS can serve as a label-free first pass over archived VIR data and, where even a small geologic map exists, can be tuned on it to resolve units near the grid scale and flag similar ground elsewhere, as it did at Azacca. The same workflow can be extended to the full LAMO dataset to build a ranked list of Occator-like sites.

\section{Conclusions}
\label{sec:conclusion}
We presented Graph \(K\)-Subspaces (GKSS), a clustering method that fits one low-dimensional subspace per cluster and uses a spatial graph built only over observed pixels. On the Indian Pines and Salinas benchmarks, GKSS gave the highest label-tuned BA on Indian Pines (0.635) and the highest BA of the five methods on both scenes when no labels were used (0.49 and 0.62), and its accuracy changed little when its graph weight was moved by a factor of two. Under gaps, seams, and noise measured from Dawn VIR data, GKSS lost at most 5.2 BA points, while the best label-tuned competitor lost up to 13.8, and its clean-data lead over GKSS disappeared on both scenes. Applied to VIR observations of Ceres without Ceres labels, GKSS produced stable, spatially coherent units that do not follow observation seams and isolated Occator crater as a single unit. Tuned on four mapped units of Occator, it gave Cerealia Facula a cluster of its own in every random start while still passing the stability and seam checks, and outside Occator its Vinalia cluster appeared only near Azacca crater, on ground with the weaker OH band and deeper carbonate band also seen at Cerealia.

The main advantage of GKSS over existing practice is that it remains the most accurate of the methods we ran without labels, and it needs no filling in of missing data, which is the normal situation for archived planetary spectra. This makes it a practical first-pass survey tool for imaging-spectrometer archives such as VIR: it can flag spectrally distinct units and candidate analog sites for detailed follow-up, and a global Occator-analog survey could help choose targets for a future Ceres sample-return mission.

GKSS also has limitations. On clean, complete Salinas data with labels available for tuning, \egf{} is more accurate, and even \(K\)-means and SPCA+KM score higher than GKSS with tuned settings. Its subspace dimension \(d\) is also more sensitive than its graph parameters, and with label-tuned settings seams cost it up to 3.9 BA points, more than gaps or noise. Without labels, the graph merges units close to its own size, so Cerealia separates only in the Occator-tuned fit and Vinalia in neither; the tuned fit also recovers the rim poorly and does not carry over to a crop around the crater (Section~\ref{sec:results:occator}). Fitting on a finer grid or building the graph over individual footprints are natural next steps. A small geologic map such as Occator's could also be used more directly, as pairwise constraints on the clustering rather than only to choose its parameters, with a geologist queried for the most informative pairs \cite{lipor2017superpac,lipor2015margin}. The number of clusters must be set in advance, and only part of the Ceres map stays stable when it changes, so a reliable label-free way to choose \(K\) is still needed. Finally, our benchmarks are terrestrial scenes, and the degradation transplants VIR's coverage, seams, and noise but not Ceres mineralogy. We plan to apply GKSS to the full LAMO dataset to build a ranked catalog of Occator-analog sites.

\acknowledgements
This work was supported by NASA Discovery Data Analysis Program 80NSSC25M0030 and NSF CAREER CIF-2046175.
The authors used Claude (Anthropic) to help write the code that generated the figures as well as format the LaTeX tables and figures. All AI-generated content was reviewed and edited by the authors, who take full responsibility for the content of this paper.

\bibliographystyle{IEEEtran}
\bibliography{bibliography}

\thebiography

\begin{arxivbio}{David Biun}{\includegraphics[width=25mm,height=32mm]{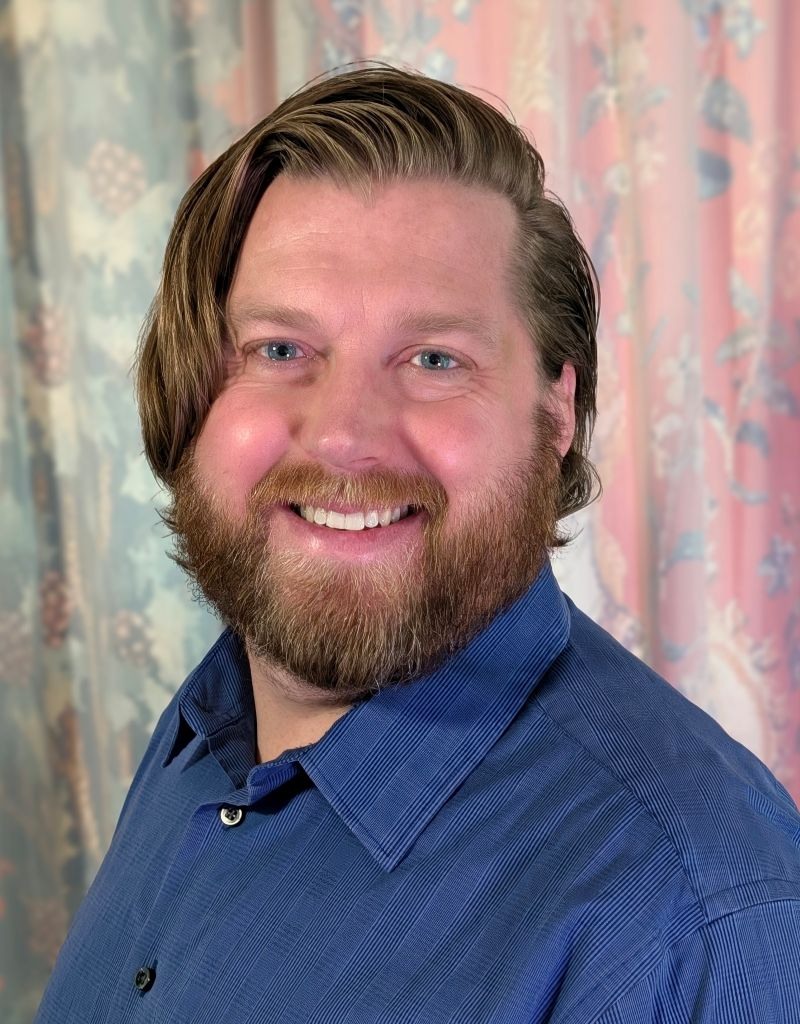}}
received his B.A.\ in Music from the University of Rochester before moving to a career in winemaking for over a decade.
He is currently in the final year of his Master's degree in Electrical and Computer Engineering at Portland State University.
His coursework is focused on computer vision and machine learning, and he is preparing to defend his thesis on subspace clustering algorithms.
He is also a researcher on a NASA Discovery Data Analysis Program project analyzing hyperspectral imaging of Ceres to identify and map regions of mineralogical interest for future sampling missions.
\end{arxivbio}

\begin{arxivbio}{Bryn King}{\includegraphics[width=25mm,height=32mm]{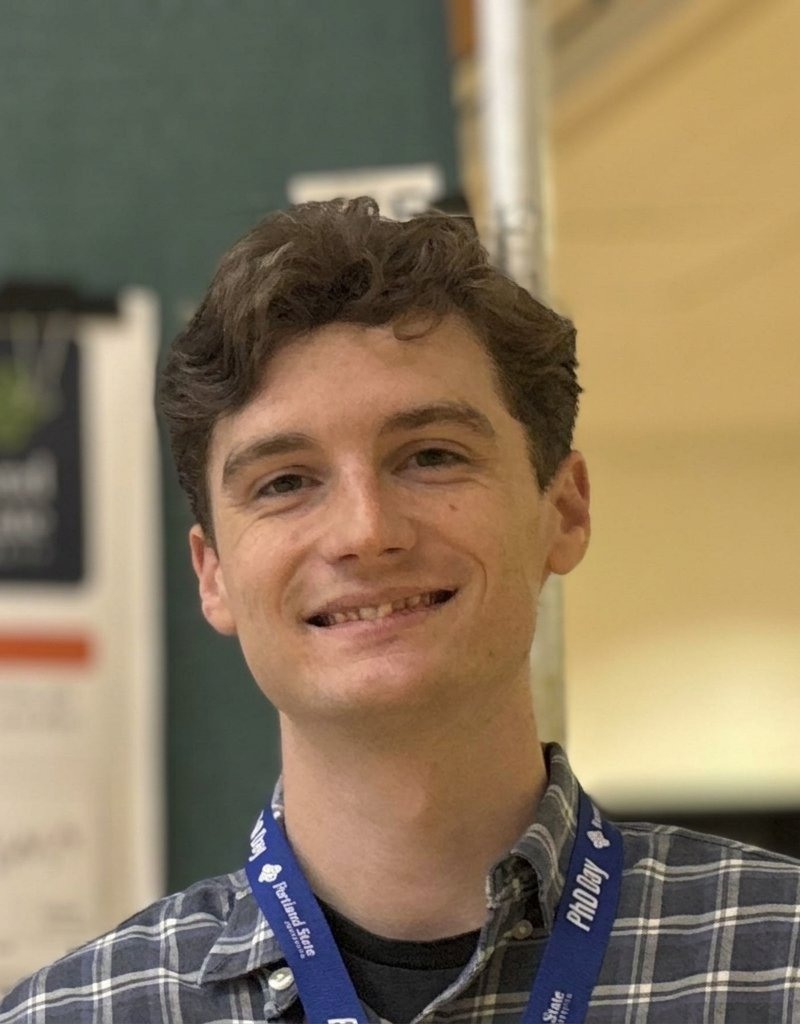}}
is an undergraduate research assistant in the Environmental Sensing Lab at Portland State University, with a focus on signal processing and imaging techniques.
He is pursuing his bachelor's degree in Electrical Engineering.
Areas of interest include automation and control systems.
\end{arxivbio}

\begin{arxivbio}{Kieran Brown}{\includegraphics[width=25mm,height=32mm]{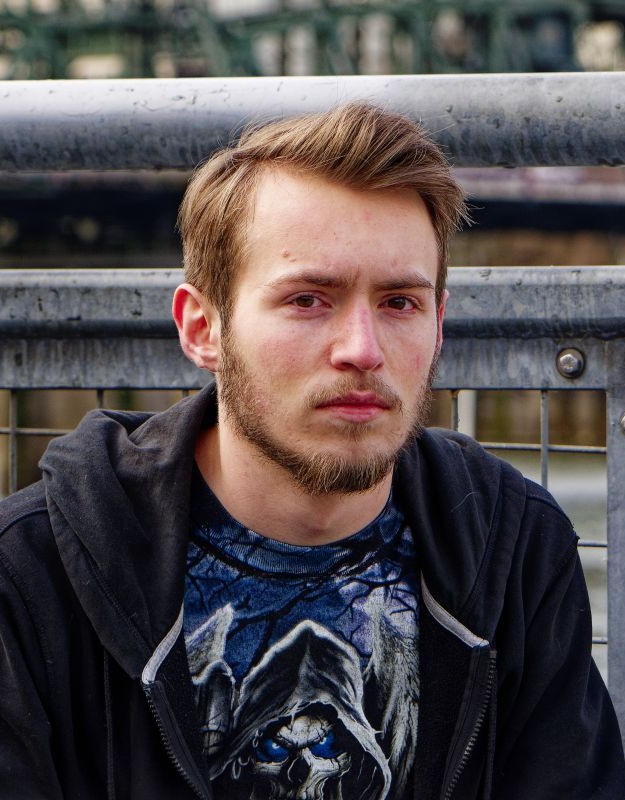}}
is an undergraduate student at Portland State University majoring in Computer Engineering.
With a lifelong passion for computers and science, he has an interest in the development and optimization of tooling and processing pipelines for remote sensing work.
Through Aeolis Research, he is currently a collaborator on the Mastcam-Z camera team on NASA's Perseverance~rover.
\end{arxivbio}

\begin{arxivbio}{George McDonald}{\includegraphics[width=25mm,height=32mm]{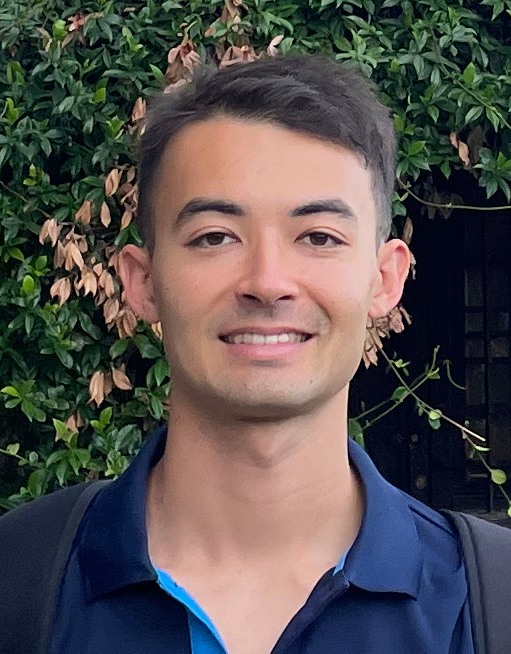}}
received his B.S.\ in Physics from Cornell University (2014) and a Ph.D.\ in Planetary Science from the Georgia Institute of Technology (2018).
He is currently a Research Assistant Professor of Electrical \& Computer Engineering at Portland State University.
He uses a combination of remote sensing with spacecraft instrumentation and theory to understand processes occurring in the atmospheres and on the surfaces of planetary bodies.
He uses imagery, spectroscopy, and in-situ sensing to understand modern-day environmental changes on the terrestrial planets, and uses numerical simulations to understand the planetary boundary layers.
Prof.\ McDonald is currently a Collaborator on the Mastcam-Z camera team and Mars Environmental Dynamics Analyzer (MEDA) on NASA's Perseverance rover, as well as a Collaborator on the Rover Environmental Monitor Station (REMS) on the Curiosity rover.
He received a Career Development Award from the Lunar and Planetary Institute in 2015.
\end{arxivbio}

\begin{arxivbio}{Ryan Park}{\includegraphics[width=25mm,height=32mm]{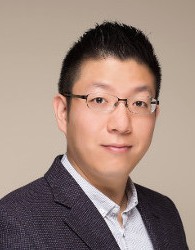}}
is a Principal Engineer and Supervisor of the Solar System Dynamics Group at NASA's Jet Propulsion Laboratory.
His group predicts the orbits of planets, planetary moons, asteroids, and comets for space missions and researchers worldwide.
His research focuses on spacecraft navigation, satellite geodesy, and planetary dynamics, with an emphasis on high-precision estimation and dynamical modeling for planetary exploration.
He has contributed to numerous space missions, serving as a Co-Investigator on Juno, Psyche, and Europa Clipper, and as Principal Investigator of the Advanced Pointing Imaging Camera and Gravity Imaging Radio Observer.
Dr.\ Park is an Adjunct Professor at the University of Southern California and a Fellow of the American Astronautical Society.
\end{arxivbio}

\begin{arxivbio}{John Lipor}{\includegraphics[width=25mm,height=32mm]{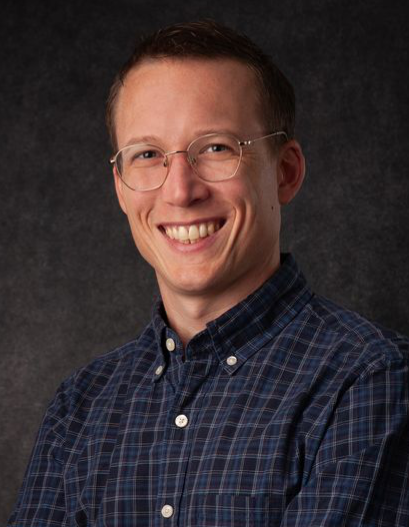}}
is an Associate Professor Electrical \& Computer Engineering and a Distinguished
Research Scientist at Metron, Inc. He is a recipient of the Defense Advanced Research
Projects Agency (DARPA) Young Faculty Award, the DARPA Director’s Fellowship, and
the National Science Foundation CAREER Award. Dr. Lipor’s primary research focuses
on active and adaptive methods in machine learning, with an emphasis on applications in
environmental sensing and monitoring.
\end{arxivbio}


\end{document}